\documentclass{article}

\usepackage[utf8]{inputenc}
\usepackage[T1]{fontenc}

\usepackage{natbib}
\usepackage[dblblindworkshop, final]{neurips_2026}

\workshoptitle{8th Robot Learning Workshop: Is Physical AI Going Zero-Shot?}

\setcitestyle{numbers,square,comma}

\usepackage[utf8]{inputenc} %
\usepackage[T1]{fontenc}    %
\usepackage{hyperref}       %
\usepackage{url}            %
\usepackage{booktabs}       %
\usepackage{amsfonts}       %
\usepackage{nicefrac}       %
\usepackage{microtype}      %
\usepackage{xcolor}         %
\usepackage{graphicx} 
\usepackage{float}
\usepackage{algorithm}
\usepackage{algorithmic}
\usepackage{chngcntr}
\usepackage[T1]{fontenc}
\usepackage{caption}
\usepackage{capt-of}
\definecolor{mateuszedit}{HTML}{0000CC}
\definecolor{mateuszcomment}{HTML}{0000CC}
\definecolor{mahraedit}{HTML}{FF69B4}
\definecolor{mateuszfinaledit}{HTML}{DC143C}

\newcommand{\mateuszEditAccepted}[1]{#1}

\newcommand{\mahraEditAccepted}[1]{#1}

\title{Reliability-Aware Foundation-Model Supervision for Label-Efficient Robotic Perception}

\author{%
  Mahra Alhosani \\
  Technology Innovation Institute (TII)\\
  Abu Dhabi, UAE \\
  \texttt{mahra.alhosani@tii.ae} \\
  \And
  Mateusz Ochal \\
  Technology Innovation Institute (TII)\\
  Abu Dhabi, UAE \\
  \texttt{mateusz.ochal@tii.ae}
}

\begin{document}

\maketitle

\begin{abstract}
\mateuszEditAccepted{Foundation models are pretrained predominantly on RGB imagery available online, and rarely see the sensing conditions autonomous robots and systems encounter in deployment, such as thermal imaging. We investigate whether off-the-shelf foundation models, such as SAM3, Grounded-SAM2, and YOLO-World, can act as effective automatic annotators for task-specific object detectors, reducing the annotation burden. We use these foundation models as pseudo-label teachers within the Plug-and-Play Active Learning (PPAL) framework, which selects the most informative samples for annotation across a series of active-learning rounds. To determine when their pseudo-labels can be trusted, we introduce an agreement-based reliability mechanism that combines teacher confidence with spatial agreement between the foundation-model teacher and the task-specific student's predictions. \mahraEditAccepted{The results show that teacher--student agreement helps identify reliable pseudo-labels in RGB images. Although filtering and weighting strategies reduce object detection performance, a budget-aware approach combining pseudo-labels with selective ground-truth replacement achieves performance comparable to GT-PPAL while reducing human annotation effort.} We additionally evaluate the framework under an RGB-to-thermal maritime domain shift, where foundation-model pseudo-label quality is substantially lower than on RGB imagery, showing that predictions cannot be assumed to generalize reliably across sensing domains. \mahraEditAccepted{Overall, our findings highlight the potential of foundation-model pseudo-labels to reduce annotation effort, while emphasizing the importance of preserving informative supervision when applying reliability-aware strategies.}}
\end{abstract}

\section{\mateuszEditAccepted{Introduction}}

\mateuszEditAccepted{Foundation models are increasingly deployed in robotic perception, but adapting them to new environments still depends on costly manual annotation}.
Active learning (AL) reduces this
cost by selecting informative samples for annotation~\cite{c1}, with
methods such as Plug-and-Play Active Learning (PPAL) combining uncertainty
and diversity for efficient sample selection~\cite{c2}. However, the
selected samples still require reliable supervision.

Foundation models such as SAM~\mateuszEditAccepted{\cite{c10}}, \mateuszEditAccepted{Grounded-SAM2~\cite{c4,c20,c16}}, and
YOLO-World~\cite{c5} \mateuszEditAccepted{act as automatic teachers, offering pseudo-labeling supervision} with little or no task-specific training. However, noisy \mateuszEditAccepted{teacher} pseudo-labels
can degrade \mateuszEditAccepted{the student model's} training, particularly under domain shift.
\mateuszEditAccepted{Existing teacher--student approaches mitigate this using confidence-based selection~\cite{c6,c7} alone, which may not fully capture reliability.}

We investigate foundation models as automatic teachers for \mateuszEditAccepted{label-efficient}
adaptation of robotic perception models. \mahraEditAccepted{We extend PPAL with foundation-model-generated pseudo-labels and investigate how teacher confidence and spatial teacher--student agreement can be used to filter or weight pseudo-labels, examining their effects on annotation reliability and object detection performance.} The framework is evaluated on \mateuszEditAccepted{the COCO10-20k subset}
and thermal maritime imagery to assess its behavior under \mateuszEditAccepted{domain
shift}. \mateuszEditAccepted{Our main contributions are:}
(1) \mateuszEditAccepted{Integrating foundation-model pseudo-label supervision into the active-learning loop for low-budget object-detector adaptation;}
(2) \mahraEditAccepted{Investigating teacher confidence and teacher--student agreement as reliability signals for pseudo-label filtering and weighting, and analyzing their impact on object detection performance};
(3) Evaluating the framework under RGB-to-thermal \mateuszEditAccepted{domain shift} to study the limitations of foundation-model supervision.
\begin{figure}[H]
    \centering
    \includegraphics[
        width=\columnwidth,
        trim={1cm 8cm 1cm 2.5cm},
        clip
    ]{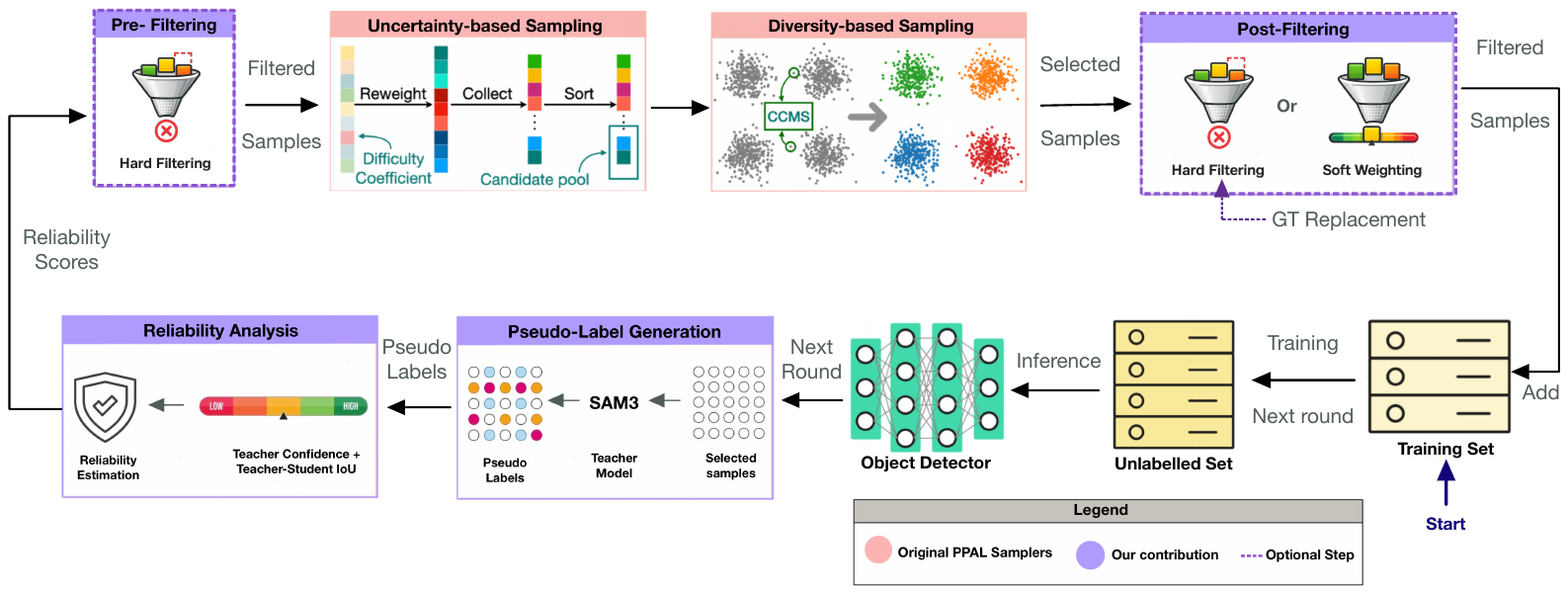}
    \vspace{-4pt}
    \captionsetup{font=footnotesize}
    \caption{Overview of the proposed foundation-model-assisted active learning framework. PPAL selects informative samples using uncertainty- and diversity-based sampling, while SAM3 provides pseudo-label supervision. Teacher confidence and teacher--student agreement are used to estimate pseudo-label reliability. Reliability-aware filtering can be applied either before sample selection (pre-filtering) or after PPAL selection (post-filtering), after which the retained supervision is added to the training set for the next active learning round.}
    \label{fig:framework}
    \vspace{-6pt}
\end{figure}
\section{\mateuszEditAccepted{Related Work}}

\textbf{Active Learning for Object Detection.}
For object detection, acquisition strategies typically consider uncertainty,
diversity, or both. Core-set selection promotes diversity
by selecting representative samples in feature space~\cite{c8}, while
\mateuszEditAccepted{MI-AOD (Multiple Instance Active Learning for Object Detection)} considers both image-level and instance-level informativeness~\cite{c9}. More recently, Plug-and-Play Active Learning
(PPAL) combines difficulty-calibrated uncertainty with category-aware
diversity and can be applied without modifying the detector
architecture~\cite{c2}\mateuszEditAccepted{, making it straightforward to pair with an external foundation-model teacher -- the setting we build on here}. \mateuszEditAccepted{AL4FM~\cite{c17} and a concurrent method~\cite{c18} similarly combine foundation-model boxes with active learning for detection annotation on remote-sensing imagery, but neither assesses reliability via teacher--student agreement.}
\mateuszEditAccepted{Core-set selection, MI-AOD, and PPAL primarily address \emph{which} samples should be annotated and generally assume that the selected samples receive human-provided labels. AL4FM and the concurrent method instead route every selected sample to a human annotator who reviews and corrects each foundation-model box, whereas our filtering strategies with GT replacement decide automatically, per image, whether human input is needed at all.}
\mateuszEditAccepted{Our work instead asks whether foundation-model pseudo-labels can replace those human labels for \emph{label-efficient} supervision, using teacher--student reliability within the active-learning loop to decide when they can be trusted.}

\textbf{Foundation Models for Robotic Perception and Annotation.}
Foundation models provide \mateuszEditAccepted{detection and segmentation}
capabilities supporting automatic annotation. SAM provides
promptable segmentation~\cite{c10}, \mateuszEditAccepted{Grounded-SAM2} combines open-vocabulary
grounding\mateuszEditAccepted{~\cite{c20}} with segmentation~\mateuszEditAccepted{\cite{c16}}, YOLO-World
performs open-vocabulary object detection~\cite{c5}, and SAM3 extends
promptable segmentation toward concept-based detection~\cite{c3}.
\mateuszEditAccepted{However, their predictions may contain fragmented, duplicated, or incorrect detections and may degrade under domain shift, so we treat them as noisy pseudo-labels rather than ground-truth annotations.}
\mateuszEditAccepted{FM-FSOD~\cite{c22} and FSOD-VFM~\cite{c23} instead use foundation-model features as the detector's backbone or proposal source for few-shot detection, contributing representations rather than pseudo-label supervision for a separate student.}
\mahraEditAccepted{RGB-to-thermal domain adaptation has been explored through feature
alignment, pseudo-labeling, and teacher--student adaptation. D3T~\mateuszEditAccepted{\cite{c19}},
for example, uses a dual-domain teacher framework to bridge the RGB--thermal
gap. In contrast, we keep the foundation-model teacher fixed and study the
reliability of its pseudo-labels under this \mateuszEditAccepted{domain shift}.}

\textbf{Pseudo-Label Reliability and Teacher--Student Learning.}
\mateuszEditAccepted{Teacher--student methods such as STAC~\cite{c11}, Unbiased
Teacher~\cite{c6}, and Soft Teacher~\cite{c7} exploit unlabeled data
through confidence-based pseudo-label selection, filtering, or weighting,
without addressing localization reliability under distribution shift.} ALWOD uses student--teacher
disagreement together with uncertainty for active sample
selection~\cite{c14}.
\mateuszEditAccepted{xPAND~\cite{c21} similarly rejects pseudo-labels via IoU-based confirmation, but \mateuszEditAccepted{relies only on the teacher's own predictions to do so}.}
\mahraEditAccepted{In contrast, we investigate spatial teacher--student agreement alongside teacher confidence to assess the reliability of foundation-model-generated pseudo-labels and determine whether they should be retained, rejected, or weighted during active learning.}

\section{\mateuszEditAccepted{Method}}
\textbf{Overall Framework.}
\label{sec:overview}
\mahraEditAccepted{We consider an active learning setting with a small labeled set
$\mathcal{L}$ and a larger unlabeled pool $\mathcal{U}$. Our framework
(Fig.~\ref{fig:framework}) extends PPAL~\cite{c2} by introducing a
foundation-model teacher as an alternative source of supervision during
active learning. At each round, the task-specific student detector is
trained on the current training set and used by PPAL to select informative
samples from $\mathcal{U}$ through uncertainty- and diversity-based
sampling.}
\mahraEditAccepted{Foundation-model pseudo-labels are generated for the selected samples and
their reliability is assessed using teacher confidence together with
teacher--student spatial agreement. We investigate two possible locations
for reliability filtering within the active-learning loop. In
\emph{pre-filtering}, pseudo-label reliability is used to filter candidate
samples before PPAL selection. In \emph{post-filtering}, PPAL first selects
informative samples and reliability-aware hard filtering or soft weighting
is subsequently applied before the supervision is added to the training
set. The updated detector is then trained and used in the next round.}

\textbf{Active Sample Selection.}
\mateuszEditAccepted{At active learning round $r$, the student detector is trained using the currently available supervision and PPAL~\cite{c2} produces a query set $\mathcal{Q}_r \subset \mathcal{U}$ for annotation, using the uncertainty- and diversity-based sampling described above.}
In conventional PPAL, the selected samples are annotated using ground
truth \mateuszEditAccepted{(we refer to this configuration as GT-PPAL)} before being added to the labeled training set. \mateuszEditAccepted{In our framework, pseudo-labels generated by a foundation-model teacher can replace this supervision, reducing dependence on manual annotation across successive active learning rounds.} \mateuszEditAccepted{Used with no reliability step at all, this is the \emph{Unfiltered} baseline \mahraEditAccepted{in Sec.~\ref{sec:reliability2}.}}

\textbf{Foundation-Model Pseudo-Label Generation.}
For each sample selected by PPAL, a foundation-model teacher generates
object-level pseudo-labels for the target classes. We use SAM3~\cite{c3}
as the primary teacher. The model is
prompted with the target class concepts and produces segmentation masks
together with confidence scores. \mateuszEditAccepted{Since the student detector requires
bounding-box annotations, the masks are converted into
object-level boxes. Raw teacher outputs may contain fragmented masks, duplicate detections,
or geometrically implausible boxes, so we apply a refinement
pipeline before using them for student supervision.} \mateuszEditAccepted{Predictions belonging to the same object are grouped, low-confidence and geometrically invalid predictions are removed, and non-maximum suppression is applied to eliminate duplicates.} The resulting
pseudo-label set for an image $x$ is denoted by
$\tilde{\mathcal{Y}}(x)$, where each pseudo-label contains a class label,
bounding box, and teacher confidence score.

\textbf{Teacher--Student Reliability Assessment.}
Teacher confidence alone may not fully capture pseudo-label reliability,
particularly under domain shift. We therefore use the task-specific
student as an additional reliability signal. \mahraEditAccepted{For each teacher pseudo-label $p$ with box $b_t$ and corresponding
student prediction $b_s$, we define its spatial agreement $A(p)$ using the intersection over union (IoU) as},

\mahraEditAccepted{\begin{equation}
A(p)=\frac{|b_t \cap b_s|}{|b_t \cup b_s|}.
\end{equation}}
We combine teacher confidence $c_t$ and teacher--student agreement using
three reliability-aware strategies\mateuszEditAccepted{, applied to each pseudo-label $p \in \tilde{\mathcal{Y}}(x)$}. \emph{Hard filtering} retains $p$ if

\begin{equation}
c_t(p) \geq \tau_h
\quad \lor \quad
[c_t(p) \geq \tau_m \land A(p) \geq \tau_{IoU}],
\end{equation}

where \mateuszEditAccepted{$\tau_h=0.90$ is the high-confidence threshold, $\tau_m=0.80$ is the medium-confidence threshold, and $\tau_{IoU}=0.50$ is the minimum required teacher--student agreement.} In hard filtering, rejected pseudo-labels are removed from an image, and an image is excluded from training only when none of its pseudo-labels remain. The objects of removed pseudo-labels are therefore left unlabeled in the images that are kept.
As a control, a random filtering baseline (\emph{RandomFilter}) keeps, in each round, the same number of images as PostFilter, chosen at random from the 400 PPAL-selected images, together with all of their pseudo-labels.
The \emph{GT-replacement} variant (\emph{PostFilter+GT}) applies the same criterion, but images left with no pseudo-labels are annotated with ground truth instead of being discarded. A \emph{budget-aware} variant (\emph{PostFilter+GT+Budget}) instead ranks the 400 selected images by their average teacher confidence, computed as the mean confidence score of all pseudo-labels in each image, without considering teacher--student agreement. The 150 images with the lowest average confidence are sent for ground-truth annotation, while the remaining 250 receive pseudo-label supervision with PostFilter applied, thereby limiting human annotation costs.
\mateuszEditAccepted{\emph{Soft weighting}} \mateuszEditAccepted{(\emph{SoftWeight} in Sec.~\ref{sec:reliability2})} \mahraEditAccepted{instead retains pseudo-labels and assigns
\begin{equation}
w_p = c_t(p)\max(A(p),0.5),
\end{equation}
where the 0.5 floor, consistent with the IoU threshold used for hard
filtering, retains low-agreement pseudo-labels rather than discarding
them entirely; this value is fixed across all experiments. The resulting
weight scales the classification and bounding-box regression losses as
\begin{equation}
\mathcal{L}_{pseudo}
= w_p(\mathcal{L}_{cls}+\mathcal{L}_{bbox}).
\end{equation}}

\mahraEditAccepted{To stabilize training, we further normalize the pseudo-label weights over the current cumulative labeled set using an affine transformation, targeting a mean of 1 and a standard deviation of 0.1. This preserves their relative reliability while reducing variability in their contributions to the training loss.}
These strategies allow us to compare removing unreliable pseudo-labels
with retaining them at a reduced training weight.
\mateuszEditAccepted{Hard filtering can be applied at either loop location introduced above, giving the \emph{PreFilter} and \emph{PostFilter} variants compared in Sec.\mahraEditAccepted{~\ref{sec:reliability2}}\mateuszEditAccepted{. PreFilter uses the criterion only to restrict the candidate pool, so the images PPAL selects keep all of their teacher pseudo-labels}; GT-replacement and soft weighting act on already-selected samples and are therefore applied only at the post-filtering stage.}
\section{\mateuszEditAccepted{Experimental Setup}}

\textbf{Datasets and Active Learning Protocol.}
Experiments are conducted on the COCO10-20k subset, containing
\mateuszEditAccepted{approximately 20,000 images across ten standard COCO categories: person, car, bus, truck, boat, bicycle, motorcycle, dog, cat, and chair.}
\mateuszEditAccepted{The low-budget active learning process runs for three rounds\mateuszEditAccepted{, with the initial 400-image (2\%) labeled set counting as round 1}.} \mateuszEditAccepted{These initial images are drawn at random and labeled according to each strategy: with ground truth for GT-PPAL, with 150 ground-truth and 250 pseudo-labeled images for PostFilter+GT+Budget, and with unfiltered pseudo-labels for all other strategies, since no student is yet available to measure agreement. SoftWeight weights these first pseudo-labels by teacher confidence only.} Depending on the supervision
strategy, selected samples receive either ground-truth annotations or
foundation-model-generated pseudo-labels. We additionally evaluate \mateuszEditAccepted{domain shift} using the MassMIND thermal
maritime dataset\mateuszEditAccepted{~\cite{c15}}, focusing on the \emph{Boat} and \emph{Obstacle}
categories, \mateuszEditAccepted{to assess foundation-model supervision under an RGB-to-thermal shift.}

\textbf{Models, Baselines, and Evaluation.}
\label{sec:reliability2}
We use RetinaNet with a ResNet-50 FPN as the student detector within
PPAL~\cite{c2}, and SAM3~\cite{c3} as the primary pseudo-label teacher.
\mateuszEditAccepted{Grounded-SAM2~\cite{c4,c20,c16}} and YOLO-World~\cite{c5} are additionally
evaluated as candidate teachers. \mahraEditAccepted{We compare GT-PPAL as the supervised
reference against \mahraEditAccepted{seven} pseudo-label supervision strategies: direct SAM3
pseudo-labels (\mateuszEditAccepted{Unfiltered}), hard pre-filtering (\mateuszEditAccepted{PreFilter}), hard post-filtering (\mateuszEditAccepted{PostFilter}), \mahraEditAccepted{random filtering (RandomFilter)},
hard post-filtering with GT replacement (\mateuszEditAccepted{PostFilter+GT}), soft post-weighting (\mateuszEditAccepted{SoftWeight}), and budget-aware hard post-filtering with
GT replacement (\mateuszEditAccepted{PostFilter+GT+Budget}). All strategies use the same student architecture and
active learning protocol.} \mahraEditAccepted{All student models are trained for 26 epochs using SGD with an initial
learning rate of 0.01. The active-learning process starts from 400 labeled
images (2\% of COCO10-20k), with a budget of 400 additional images per
round.} Detection performance is evaluated using standard COCO bounding-box
metrics, including mAP and AP at different IoU thresholds. Pseudo-label
quality is evaluated using precision, while teacher confidence
and teacher--student IoU are used to analyze pseudo-label reliability.

\section{Results and Discussion}
\label{sec:results}

\mateuszEditAccepted{We first evaluate pseudo-label quality, then analyze whether teacher--student agreement signals pseudo-label correctness. We then assess its impact on active learning performance, and finally test behavior under an RGB-to-thermal domain shift.}

\noindent
\begin{minipage}[c]{0.58\linewidth}
\textbf{Pseudo-Label Quality.}
Among the three candidate teachers evaluated on COCO10-20k, SAM3 achieved the highest pseudo-label quality, though all performed comparably (Table~\ref{tab:pseudo_quality}); it was therefore used for the remaining experiments.
\end{minipage}\hfill
\begin{minipage}[c]{0.38\linewidth}
\centering
\setlength{\tabcolsep}{3.5pt}
\captionsetup{font=footnotesize}
\captionof{table}{Candidate teacher comparison on the COCO10-20k subset.}
\label{tab:pseudo_quality}
\footnotesize
\begin{tabular}{lcc}
\hline
\textbf{Teacher} & \textbf{mAP} & \textbf{AP50} \\
\hline
SAM3          & \textbf{0.4780} & \textbf{0.6308} \\
Grounded-SAM2 & 0.4631 & 0.6100 \\
YOLO-World    & 0.4518 & 0.5865 \\
\hline
\end{tabular}
\end{minipage}

\textbf{Teacher--Student Reliability Analysis.}
\mateuszEditAccepted{We next investigated whether teacher confidence alone is sufficient to determine pseudo-label reliability, grouping pseudo-labels by SAM3 confidence (Table~\ref{tab:reliability_analysis}a) and by teacher--student IoU agreement (Table~\ref{tab:reliability_analysis}b).}

Teacher confidence was strongly correlated with pseudo-label correctness. 
Precision was 97.8\% for confidence above 0.90, 82.5\% for 0.80--0.90, and 64.5\% for 0.70--0.80.
However, teacher--student agreement provided additional information about pseudo-label reliability.
\begin{table}[H]
\centering
\captionsetup{font=footnotesize}
\caption{Pseudo-label reliability analysis by teacher confidence and
teacher--student agreement.}
\label{tab:reliability_analysis}

\scriptsize
\setlength{\tabcolsep}{5pt}
\renewcommand{\arraystretch}{0.95}

\vspace{0.5em}
\begin{minipage}{\linewidth}
\centering
\begin{minipage}[t]{0.25\linewidth}
\centering
\textbf{(a) Teacher Confidence}\par\vspace{3pt}
\begin{tabular}{ccc}
\hline
\textbf{Conf.} & \textbf{\# Pred.} & \textbf{Prec.} \\
\hline
0.90--1.00 & 15282 & 97.8\% \\
0.80--0.90 & 4319 & 82.5\% \\
0.70--0.80 & 2155 & 64.5\% \\
\hline
\end{tabular}
\end{minipage}%
\hspace{0.02\linewidth}
\begin{minipage}[t]{0.25\linewidth}
\centering
\textbf{(b) Teacher--Student IoU}\par\vspace{3pt}
\begin{tabular}{ccc}
\hline
\textbf{IoU} & \textbf{\# Pred.} & \textbf{Prec.} \\
\hline
0.70--1.00 & 10695 & 96.5\% \\
0.50--0.70 & 6188 & 92.0\% \\
0.30--0.50 & 1597 & 82.4\% \\
0.10--0.30 & 1197 & 74.3\% \\
\hline
\end{tabular}
\end{minipage}
\end{minipage}
\par\noindent
\centering
\textbf{(c) Joint Confidence--Agreement}\par\vspace{4pt}

\setlength{\tabcolsep}{5pt}
\begin{tabular}{cc|cc|cc}
\hline
\multicolumn{2}{c|}{\textbf{Conf. 0.70--0.80}} &
\multicolumn{2}{c|}{\textbf{Conf. 0.80--0.90}} &
\multicolumn{2}{c}{\textbf{Conf. 0.90--1.00}} \\
\hline
\textbf{IoU} & \textbf{Prec.} &
\textbf{IoU} & \textbf{Prec.} &
\textbf{IoU} & \textbf{Prec.} \\
\hline
$<0.10$ & 62.5\% & $<0.10$ & 75.1\% & $<0.10$ & 96.1\% \\
0.10--0.30 & 57.1\% & 0.10--0.30 & 72.1\% & 0.10--0.30 & 90.8\% \\
0.30--0.50 & 60.4\% & 0.30--0.50 & 79.3\% & 0.30--0.50 & 94.4\% \\
0.50--0.70 & 68.4\% & 0.50--0.70 & 85.9\% & 0.50--0.70 & 97.3\% \\
0.70--1.00 & 71.4\% & 0.70--1.00 & 88.3\% & 0.70--1.00 & \textbf{98.8\%} \\
\hline
\end{tabular}

\end{table}
\vspace{-1em}

As shown in Table~\ref{tab:reliability_analysis}(c), pseudo-labels supported by both high teacher confidence and strong student agreement were particularly reliable, reaching 98.8\% precision for teacher confidence above 0.90 and teacher--student IoU above 0.70. 
More importantly, agreement helped distinguish reliability within the medium-confidence region: predictions with teacher confidence between 0.80 and 0.90 reached 88.3\% precision when the student IoU exceeded 0.70. \mateuszEditAccepted{These observations motivated combining both signals in the reliability criterion ($\tau_h=0.90$, $\tau_m=0.80$, $\tau_{IoU}=0.50$): predictions above $\tau_h$ are accepted directly, while medium-confidence predictions are retained only when teacher--student agreement is observed.} \mateuszEditAccepted{However, the student learns from the teacher's pseudo-labels in earlier rounds, so it may copy the teacher's errors. The two signals are therefore not fully independent, and these precision gains may overstate the value of agreement.}

\begin{figure}[b]
    \centering
    \includegraphics[width=0.95\textwidth]{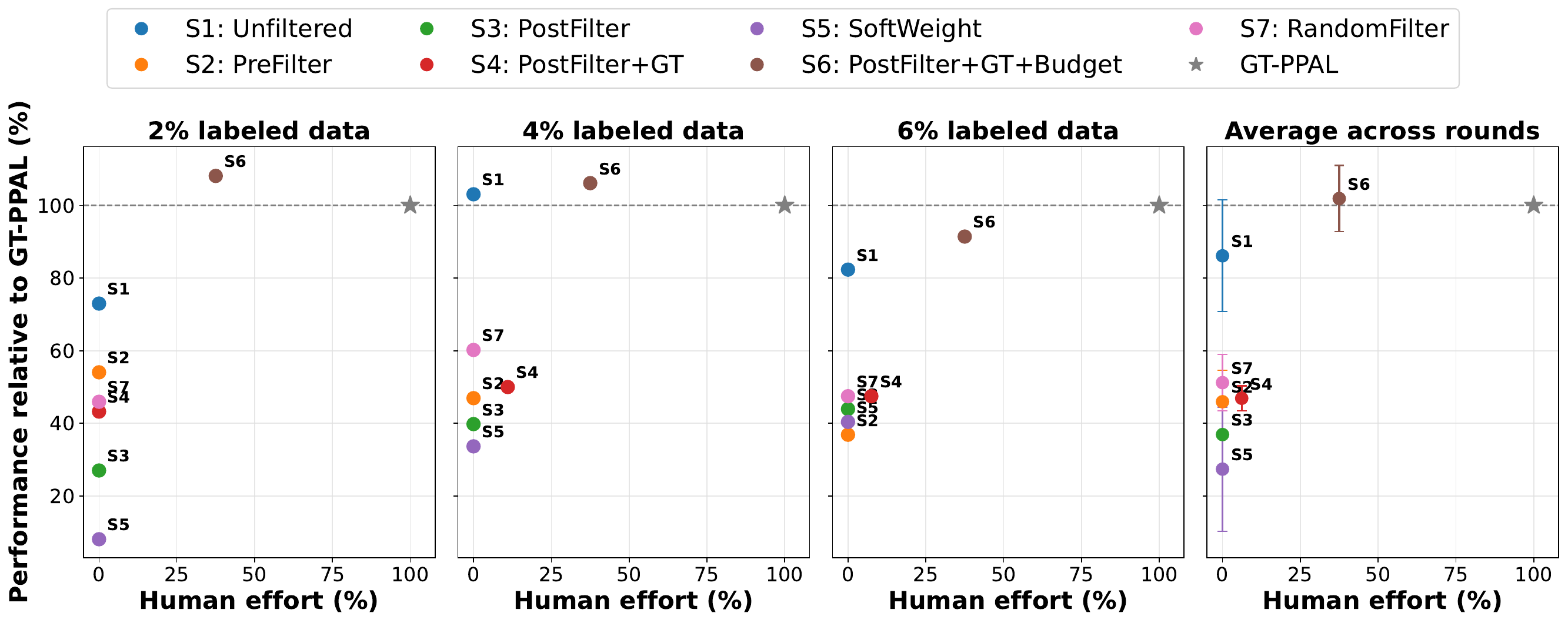}
    \captionsetup{font=footnotesize}
    \caption{Active learning performance and human annotation effort across pseudo-label supervision strategies. The first three panels show performance at 2\%, 4\%, and 6\% labeled data, respectively, while the final panel shows the average relative performance across rounds with standard-deviation error bars. Performance is normalized to GT-PPAL (100\%) at each round. The horizontal axis represents human annotation effort (\%), with GT-PPAL shown as the reference at 100\%. S1--S7 denote the strategies listed in the legend.}
    \label{fig:filtering_results}
\end{figure}

\mateuszEditAccepted{Table~\ref{tab:filtering_stats} reports how many of the selected images each strategy keeps with pseudo-labels and how many it sends to ground-truth annotation; the first round is not filtered. PostFilter discards images left without pseudo-labels, while PostFilter+GT annotates these images with ground truth instead. PostFilter+GT+Budget uses a fixed split of 250 pseudo-labeled and 150 ground-truth images per round, \mateuszEditAccepted{SoftWeight and PreFilter keep all selected images, the latter because it filters before selection,} and RandomFilter keeps as many images as PostFilter.}

\begin{table}[H]
\centering
\captionsetup{font=footnotesize}
\caption{\mateuszEditAccepted{Images per active-learning round: drawn at random in round 1 or selected by PPAL in later rounds (Before), kept with pseudo-labels (After), and annotated with ground truth (GT). Round 1 is not filtered.}}
\label{tab:filtering_stats}
\scriptsize
\setlength{\tabcolsep}{5pt}
\begin{tabular}{l|ccc|ccc|ccc}
\hline
& \multicolumn{3}{c|}{\mateuszEditAccepted{Round 1}}
& \multicolumn{3}{c|}{Round 2}
& \multicolumn{3}{c}{Round 3} \\
\hline
Method & \mateuszEditAccepted{Before} & \mateuszEditAccepted{After} & \mateuszEditAccepted{GT}
       & \mateuszEditAccepted{Before} & \mateuszEditAccepted{After} & \mateuszEditAccepted{GT}
       & \mateuszEditAccepted{Before} & \mateuszEditAccepted{After} & \mateuszEditAccepted{GT} \\
\hline
\mateuszEditAccepted{Unfiltered} & \mateuszEditAccepted{400} & \mateuszEditAccepted{400} & \mateuszEditAccepted{0} & \mateuszEditAccepted{400} & \mateuszEditAccepted{400} & \mateuszEditAccepted{0} & \mateuszEditAccepted{400} & \mateuszEditAccepted{400} & \mateuszEditAccepted{0} \\
PreFilter & \mateuszEditAccepted{400} & \mateuszEditAccepted{400} & \mateuszEditAccepted{0} & 400 & 400 & 0 & 400 & 400 & 0 \\
PostFilter & \mateuszEditAccepted{400} & \mateuszEditAccepted{400} & \mateuszEditAccepted{0} & 400 & 309 & 0 & 400 & 334 & 0 \\
PostFilter+GT & \mateuszEditAccepted{400} & \mateuszEditAccepted{400} & \mateuszEditAccepted{0} & 400 & 356 & 44 & 400 & 370 & 30 \\
PostFilter+GT+Budget & \mateuszEditAccepted{400} & \mateuszEditAccepted{250} & \mateuszEditAccepted{150} & 400 & 250 & 150 & 400 & 250 & 150 \\
SoftWeight & \mateuszEditAccepted{400} & \mateuszEditAccepted{400} & \mateuszEditAccepted{0} & 400 & 400 & 0 & 400 & 400 & 0 \\
RandomFilter & \mateuszEditAccepted{400} & \mateuszEditAccepted{400} & \mateuszEditAccepted{0} & 400 & 309 & 0 & 400 & 334 & 0 \\
\hline
\end{tabular}
\end{table}

\textbf{Impact on Active Learning Performance.}
\mahraEditAccepted{We evaluate the trade-off between active learning performance and annotation effort, using GT-PPAL as the supervised reference (100\%). For each strategy, Fig.~\ref{fig:filtering_results} reports the average relative performance
across the 2\%, 4\%, and 6\% labeled-data rounds, together with the corresponding
human and teacher-generated annotation effort.} Error bars show the sample standard deviation across these three rounds rather than across independent training runs, as repeating the full active-learning pipeline with multiple random seeds would require substantial computation. \mateuszEditAccepted{Since Unfiltered, PreFilter, PostFilter, PostFilter+GT, and RandomFilter train on identical data in the first round, their spread at 2\% (about 27--73\%) reflects run-to-run training variance, amplified by the low absolute mAP at this stage. Differences between strategies smaller than this spread should be read with caution.}

\mahraEditAccepted{Direct SAM3 pseudo-label supervision (\mateuszEditAccepted{Unfiltered}) retained 86.1\% of GT-PPAL performance
without additional human annotation. Hard pre-filtering (\mateuszEditAccepted{PreFilter}), hard post-filtering
(\mateuszEditAccepted{PostFilter}), and soft post-weighting (\mateuszEditAccepted{SoftWeight}) reduced the average performance to 46.0\%,
36.9\%, and \mahraEditAccepted{27.4\%}.}
\mateuszEditAccepted{The reliability criterion identifies high-precision pseudo-labels (Table~\ref{tab:reliability_analysis}), yet applying it reduces detection performance. Keeping only correct pseudo-labels may therefore be insufficient for effective training; there are two possible reasons for this. First, the medium-confidence pseudo-labels rejected by hard filtering are still 72--79\% precise (Table~\ref{tab:reliability_analysis}c), so filtering removes many real objects from images that stay in training, \mateuszEditAccepted{where they may be learned as background}. Second, images left without pseudo-labels are discarded, which reduces the amount of training data (Table~\ref{tab:filtering_stats}). RandomFilter, which keeps the same number of images as PostFilter but all of their pseudo-labels, reached a higher average (\mateuszEditAccepted{51.2\%} vs.\ 36.9\%), which is consistent with the first reason; however, this gap lies within the run-to-run variance observed at 2\%.}
\mateuszEditAccepted{PreFilter, in contrast, keeps all selected images and their pseudo-labels (Table~\ref{tab:filtering_stats}); its drop instead comes from restricting PPAL's selection pool before sampling, which excludes images where teacher and student disagree.} \mateuszEditAccepted{SoftWeight performed worst from the first round onward. In that round, its weights depend only on teacher confidence and, after normalization, differ little between pseudo-labels, so down-weighting alone is unlikely to explain its result. Part of it may reflect training variance; we leave a closer analysis to future work. PostFilter+GT keeps all 400 images per round, but the images it keeps still lose their rejected pseudo-labels, which may explain why it stays far below Unfiltered. \mateuszEditAccepted{PostFilter+GT+Budget instead sends the images with the lowest teacher confidence, where rejections are most likely, to human annotation.}}
\mahraEditAccepted{Hybrid strategies provided a better performance--annotation trade-off.
Budget-aware hard post-filtering with GT replacement (\mateuszEditAccepted{PostFilter+GT+Budget}) achieved the strongest overall result, reaching 101.9\% of GT-PPAL's average performance with 37.5\% human annotation. In contrast, unrestricted GT replacement (\mateuszEditAccepted{PostFilter+GT}) reached only 46.9\% average
performance. These results favor selective human annotation over aggressive filtering or unrestricted GT replacement.}

\textbf{\mateuszEditAccepted{\mateuszEditAccepted{Low-Budget} Adaptation under Domain Shift}.}
We further evaluate the framework under RGB-to-thermal domain shift
using the MassMIND maritime dataset. Foundation-model performance
degraded substantially in this setting: SAM3 achieved 0.070 mAP and
0.142 AP50, compared with 0.040 mAP and 0.061 AP50 for Grounded-SAM2~\mateuszEditAccepted{\cite{c4,c20,c16}}, as shown in \mateuszEditAccepted{Table~\ref{tab:thermal_performance}}.
The low absolute performance indicates that foundation-model
pseudo-labels cannot be assumed to remain reliable across sensing
modalities. \mateuszEditAccepted{Fig.~\ref{fig:thermal_results} shows a qualitative comparison of
ground-truth, SAM3, and Grounded-SAM2 predictions on this dataset.}

\vspace{-1em}
\begin{minipage}{0.345\linewidth}
\begin{table}[H]
\centering
\captionsetup{font=footnotesize}
\caption{Thermal-domain teacher performance on MassMIND.}
\label{tab:thermal_performance}
\footnotesize
\vspace{1em}
\centering
\begin{tabular}{lcc}
\hline
\textbf{Teacher} & \textbf{mAP} & \textbf{AP50} \\
\hline
Grounded-SAM2 & 0.040 & 0.061 \\
SAM3 & \textbf{0.070} & \textbf{0.142} \\
\hline
\end{tabular}
\end{table}
\end{minipage}
\begin{minipage}{0.65\linewidth}
\begin{figure}[H]
\centering
\centering
\includegraphics[width=\linewidth]{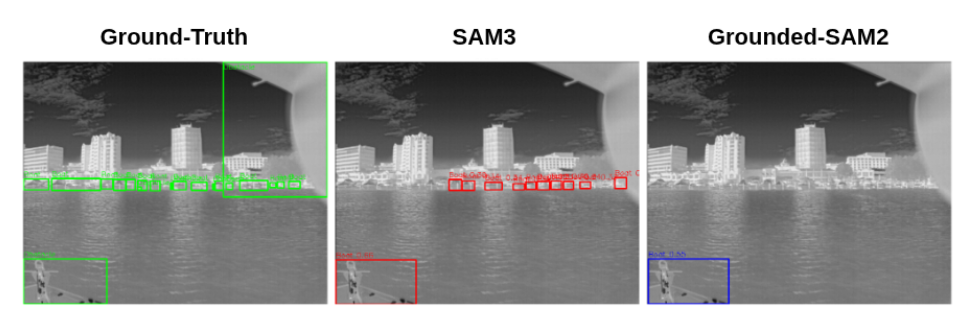}
\captionsetup{font=footnotesize}
\caption{Qualitative comparison of ground-truth, SAM3, and Grounded-SAM2 predictions on MassMIND.}
\label{fig:thermal_results}
\end{figure}
\end{minipage}

\mahraEditAccepted{Within PPAL, we replaced the ground truth of the selected samples entirely with unfiltered SAM3 pseudo-labels. This setting
achieved 0.043 mAP at 2\% labeled data, compared with 0.051 for GT-PPAL.
At 6\%, performance reached 0.100 mAP compared with 0.138 for GT-PPAL,
retaining approximately 72.5\% of the supervised performance. Performance
temporarily dropped to 0.008 mAP at the intermediate 4\% round, highlighting
the sensitivity of active learning to noisy pseudo-labels under severe
domain shift.}
\mateuszEditAccepted{Given this low teacher reliability, we did not extend the reliability-aware pipeline to the thermal setting, leaving this for future work.}

\section{\mateuszEditAccepted{Conclusions}}
\label{sec:conclusion}
\mateuszEditAccepted{This work asked whether foundation models can supply automatic supervision for \mateuszEditAccepted{low-budget} robotic-perception adaptation, extending PPAL with foundation-model-generated pseudo-labels and using teacher confidence and teacher--student agreement to estimate reliability.}
\mateuszEditAccepted{PostFilter+GT+Budget matched GT-PPAL's average performance while labeling only a restricted number of samples selected per round -- a 62.5\% reduction in annotation effort.} \mateuszEditAccepted{In contrast, filtering or soft-weighting pseudo-labels with the reliability criterion performed much worse than using them unfiltered, even though the criterion finds correct labels. Keeping only correct pseudo-labels may therefore be insufficient for effective training.} \mateuszEditAccepted{A likely reason is that filtering leaves many real objects unlabeled in the images that remain in training.} Experiments under RGB-to-thermal
\mateuszEditAccepted{domain shift showed that foundation-model predictions can
degrade substantially across sensing modalities, yet unfiltered pseudo-label
supervision still retained roughly three-quarters of GT-PPAL's performance
\mateuszEditAccepted{in the third and final round} when integrated into PPAL.} \mahraEditAccepted{From a broader-impact perspective, reducing manual annotation could accelerate the adaptation of robotic perception systems to new environments and sensing modalities. However, in safety-critical applications such as maritime autonomy, unreliable pseudo-labels may propagate perception errors into downstream systems. Foundation-model supervision should therefore complement, rather than replace, validation and human oversight when deployed in safety-critical settings.} \mateuszEditAccepted{Future work will extend the reliability-aware pipeline to the thermal setting and compare against thermal domain-adaptation techniques such as D3T~\cite{c19}, in addition to exploring} adaptive reliability estimation\mateuszEditAccepted{~\cite{c24}} and human-in-the-loop correction.

\section*{Acknowledgments}
\mateuszEditAccepted{This work uses SAM3, provided by Meta AI, in accordance with the SAM License.}
\mateuszEditAccepted{This work was completed as part of a Master's thesis at the University of Girona, within the NexTech program of the Advanced Technology Research Council (ATRC).}
\mahraEditAccepted{We thank Dr. Nuno Gracias and Hayat Rajani from the University of Girona for their valuable guidance and support.}

\end{document}